\documentclass[11pt]{article}
\usepackage{smureport}
\usepackage{enumitem}
\usepackage{colortbl,tikz}

\setcitestyle{numbers,square,comma}
\newcommand{\tabhead}[2][c]{\ensuremath{\vcenter{\hbox{\shortstack[#1]{#2}}}}}

\NewDocumentCommand{\arxivholdfigure}{mm}{%
  \RenewDocumentEnvironment{#1}{O{tbp}+b}{\long\gdef#2{##2}}{}%
}

\newenvironment{arxivpair}[2]{%
  \par\noindent
  \def\arxivpairedfigure{#2}%
  \def\arxivfigurewidth{\dimexpr.97\linewidth-#1\linewidth\relax}%
  \begin{minipage}[t]{#1\linewidth}
    \vspace{0pt}\setlength{\parskip}{5pt}%
    \titleformat{\paragraph}[block]{\normalfont\bfseries\raggedright\hyphenpenalty=10000}{}{0pt}{}%
    \titlespacing*{\paragraph}{0pt}{4pt}{1pt}%
    \raggedright
}{%
  \end{minipage}\hfill
  \begin{minipage}[t]{\arxivfigurewidth}
    \vspace{3pt}\centering
    \captionsetup{type=figure,skip=4pt,justification=raggedright,singlelinecheck=false}%
    \arxivpairedfigure
  \end{minipage}\par
}

\newenvironment{arxivdisplay}[1]{%
  \par\addvspace{12pt}\noindent
  \begin{minipage}{\linewidth}\centering
  \begin{minipage}{#1}\centering
}{%
  \end{minipage}\end{minipage}\par\addvspace{12pt}%
}
\newcommand{\arxivplacewidefigure}[1]{%
  \AddToHookNext{cmd/subsection/before}{%
    \begin{arxivdisplay}{\linewidth}
      \captionsetup{type=figure}%
      #1%
    \end{arxivdisplay}%
  }%
}

\newcommand{\eva}{\textsc{EVA}}

\newcommand{\bench}{Video2ReportBench}

\newcommand{\arxivtitle}{Connecting the Dots: Turning Video Collections into Illustrated Learning Reports}
\title{\arxivtitle}
\renewcommand{\smuheaderlogos}{%
  \raisebox{-.5\height}{\includegraphics[height=36pt]{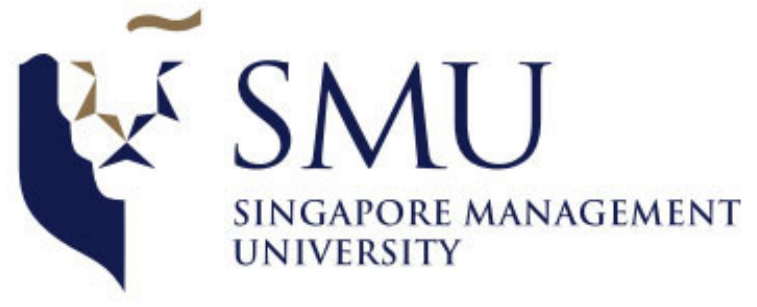}}\hfill
  \raisebox{-.5\height}{\includegraphics[height=28pt]{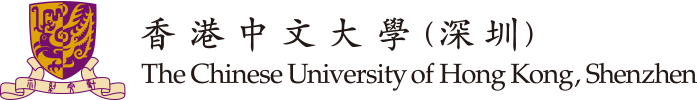}}\hfill
  \raisebox{-.5\height}{\includegraphics[height=31pt]{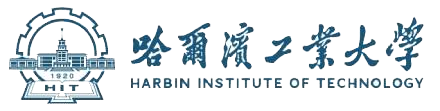}}%
}
\author{%
  Zhengyang Liang$^{1,\clubsuit}$\quad
  Ming Li$^{2,\clubsuit}$\quad
  Kun Zhu$^{3}$\quad
  Lizi Liao$^{1}$}
\smuaffiliations{\footnotesize
  $^{1}$Singapore Management University\quad
  $^{2}$The Chinese University of Hong Kong, Shenzhen\\[2pt]
  $^{3}$Harbin Institute of Technology}
\smuauthorsnote{$^{\clubsuit}$Equal contribution}
\smuinstitute{}
\smudate{December 14, 2026}
\smucontact{\href{mailto:zhengyang.l.2025@phdcs.smu.edu.sg}{zhengyang.l.2025@phdcs.smu.edu.sg}}
\smuhomepage{\href{https://liang-zhengyang.github.io/eva/}{https://liang-zhengyang.github.io/eva/}}
\renewcommand{\headrulewidth}{0pt}
\hypersetup{pdftitle={\arxivtitle},
  pdfauthor={Zhengyang Liang, Ming Li, Kun Zhu, Lizi Liao},
  pdfsubject={Illustrated learning reports from educational video collections}}

\begin{document}
\maketitle
\begin{smuabstract}
Video understanding systems answer questions about individual videos and retrieve evidence across large collections.
Learning from educational collections requires coherent, illustrated resources that connect dispersed knowledge.
Generating such reports presents two challenges: organizing this dispersed knowledge and recovering fine-grained visual evidence, such as boardwork and example explanations.
To address these challenges, we introduce \textbf{Educational Video Agent (EVA)}, a multimodal deep research framework with two complementary agents. The Memorizer dynamically synthesizes concepts, derivations, and examples scattered across videos into a source-linked hierarchy that serves as both a knowledge memory and an evolving report outline. Guided by this memory, the Researcher generates the report while selectively revisiting original video segments and frames to recover fine-grained visual evidence missing from the memory.
To evaluate this task, we introduce \textbf{Video2ReportBench}, comprising 240 educational video collections with independently constructed, source-localized knowledge references and exam questions.
On Video2ReportBench, EVA achieves 100.0\%, 90.9\%, and 73.1\% overall preference over adapted STORM, AutoSurvey, and WebWeaver, respectively. Shared memory boosts knowledge coverage by +6.18 percentage points, and up to +10.36 pp on highly complementary collections, while transferring across writer models. Just-in-time source inspection and visual presentation earn 64.6\% and 93.9\% preference over their respective ablations. Across 14 model readers, reports generated with memory improve average exam accuracy by 7.14 percentage points over reports generated without memory.
\end{smuabstract}

\setlist[itemize]{topsep=4pt,itemsep=3pt,parsep=0pt}
\raggedbottom
\widowpenalty=10000
\clubpenalty=10000
\clearpage
\begingroup
\let\arxivnormalspread\baselinestretch
\linespread{1.16}\selectfont
\begingroup
  \setlength{\parskip}{8pt}
  \setlist[itemize]{topsep=5pt,itemsep=8pt,parsep=0pt,leftmargin=3.5em,rightmargin=3.5em,before=\raggedright}
  \interlinepenalty=10000
  \hyphenpenalty=500
  \arxivholdfigure{figure}{\arxivintrofigure}
  \newcommand{\introopeninglayout}[2]{%
    \begin{arxivpair}{.407}{\arxivintrofigure}
      \vspace{1pt}%
      #1\par
    \end{arxivpair}%
    #2\par
    \setlength{\parskip}{2.5pt}%
    \AddToHookNext{para/begin}{\setlength{\parskip}{8pt}}%
  }
  \providecommand{\introopeninglayout}[2]{#1\par#2}
\introopeninglayout{%
\section{Introduction}
\label{sec:introduction}

\begin{figure}[t]
  \centering
  \includegraphics[width=\linewidth]{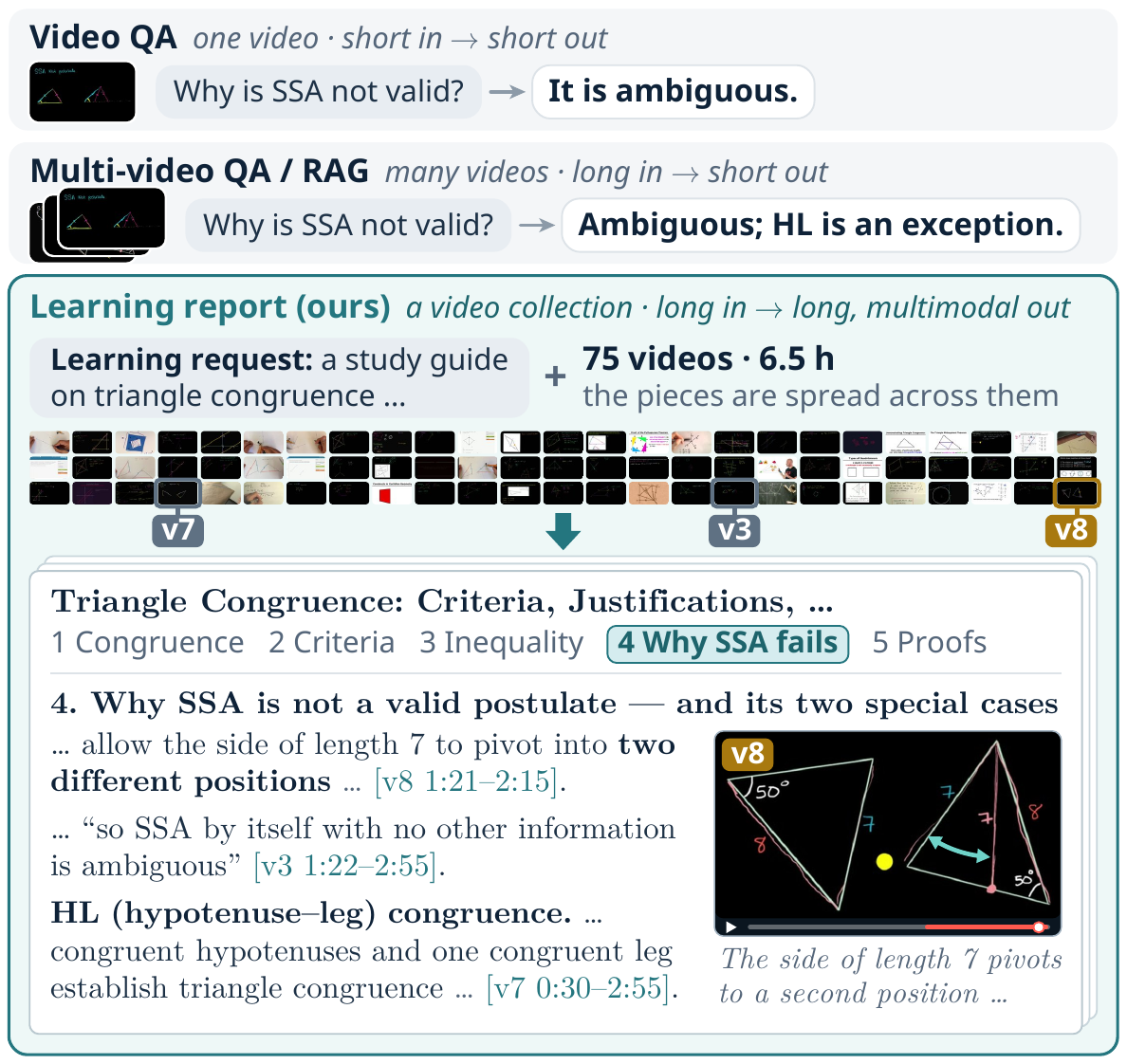}
  \caption{
    Three task forms. Video QA answers a short question
    from one video, and multi-video QA or retrieval-augmented
    generation answers it from many. Our task turns a video collection into an illustrated learning report.
  }
  \label{fig:intro}
\end{figure}

Recent advances in video understanding enable question answering over individual videos and information retrieval across large video collections \citep{miech2019howto100m,zala2023hirest,liang2026videobrowseropenwebagenticvideo}. Video question answering generates responses from video content \citep{shu2024videoxlextralongvisionlanguage,qin2025videoxl2longvideounderstandingtaskaware}, while retrieval-augmented systems such as VideoRAG \citep{10.1145/3770854.3783944} gather query-relevant evidence from a collection to support an answer. For educational videos, the goal often extends from locating a specific answer to understanding how explanations, derivations, and visual demonstrations fit together \citep{mayer1997multimedia,noetel2021video}. A definition may appear in one recording, its derivation in another, and a visual demonstration in a third. Connecting these pieces can require repeated navigation and manual synthesis \citep{yang2025videomix}.
}{%
We study \emph{multimodal learning report generation}, where a system takes a learning request and a collection of educational videos as input and produces a coherent, illustrated report for systematic study and revision. Rather than summarizing each video independently, the report integrates concepts, derivations, and visual demonstrations across the collection, interleaving explanations with original video frames and localized source citations.
}

A report should establish prerequisites before using them and connect examples to general concepts. Relevant illustrations let readers check how an explanation follows from the sources.
Recent advances in deep research have enabled agents to gather and organize evidence for structured, long-form report generation \citep{shao2024storm,li2025webweaver,zhang2026ptah}. Meanwhile, video-oriented research has explored cross-video retrieval and knowledge synthesis \citep{jeong-etal-2025-videorag}, including multi-video article generation in WikiVideo \citep{martin-etal-2026-wikivideo} and MARQUIS \citep{chakraborty-etal-2026-marquis}. Yet text-based deep research lacks native video grounding, while prior multi-video synthesis focuses on event articles or isolated queries rather than cohesive instructional synthesis.

Bridging this gap requires both global knowledge organization and fine-grained visual grounding, as essential steps in visual demonstrations often appear only on screen rather than in transcripts \citep{fu2025videomme}. For example, explaining why the side-side-angle criterion is not generally sufficient for triangle congruence requires connecting the ambiguity described in one video with a geometric construction in another, where a side pivots to produce two different triangles.

We introduce Educational Video Agent (EVA), a multimodal deep research framework that jointly constructs a source-linked memory and report outline. The Memorizer organizes related concepts, derivations, and examples across videos in this hierarchy. Guided by the memory, the Researcher writes the report and uses just-in-time source access to revisit original transcripts, clips, and frames to recover supporting evidence and intermediate reasoning steps omitted from compact summaries.

Evaluating such reports requires assessing not only their presentation quality but also how much instructional knowledge they recover and connect.
Prior work distinguishes fluency from citation support \citep{gao2023alce}, and evaluates content selection through semantic units \citep{nenkova2004pyramid} or factual precision through atomic claims \citep{min2023factscore}.
We introduce \bench{}, comprising 240 educational video collections and a knowledge-level evaluation protocol. The benchmark constructs source-localized knowledge references independently of the generation process, including merged knowledge units for measuring coverage and cross-source explanatory groups for assessing knowledge integration. Our experiments use 50 collections containing 3,854 videos and 64,999 merged knowledge units, enabling report evaluation against the instructional knowledge contained in the original source videos.

Complete-report comparisons favor EVA's illustrated reports over adapted research baselines on jointly published tasks. The paired memory study finds higher coverage, with larger gains on more complementary inputs, and frozen banks allow the organized knowledge to be reused across writers. Source-access ablations separately support revisiting original evidence alongside compact memory during writing. The selected model readers achieve higher accuracy with EVA reports than with reports generated without memory, supporting the usefulness of report text for answering fixed~questions.

\begin{samepage}
Our contributions are:
\begin{itemize}
  \item We propose \textbf{EVA}, a multimodal deep research framework that addresses fragmented knowledge and fine-grained visual grounding through two mechanisms: joint memory and outline construction to organize knowledge across videos, and just-in-time source inspection to recover visual details for evidence-grounded report generation.

  \item We introduce \emph{multimodal learning report generation} and Video2ReportBench, a benchmark comprising 240 educational video collections. It provides source-localized knowledge references, cross-video explanatory groups, and exam questions to evaluate knowledge coverage, cross-video integration, and the utility of reports.

  \item Evaluations across 13 backbones, 3 baselines, and 14 readers show that EVA wins 90.9\% and 73.1\% preference over AutoSurvey and WebWeaver, gains +6.18 pp coverage from transferable memory, retains 64.6\%--93.9\% preference via just-in-time grounding, and boosts exam accuracy by +7.14 pp.
\end{itemize}
\end{samepage}
\endgroup
\begingroup
  \interlinepenalty=10000
  \section{Related work}
\label{sec:related-work}

\begin{figure*}[t]
  \centering
\begin{tikzpicture}
  \node[anchor=south west,inner sep=0] (diagram) at (0,0)
    {\includegraphics[width=\linewidth]{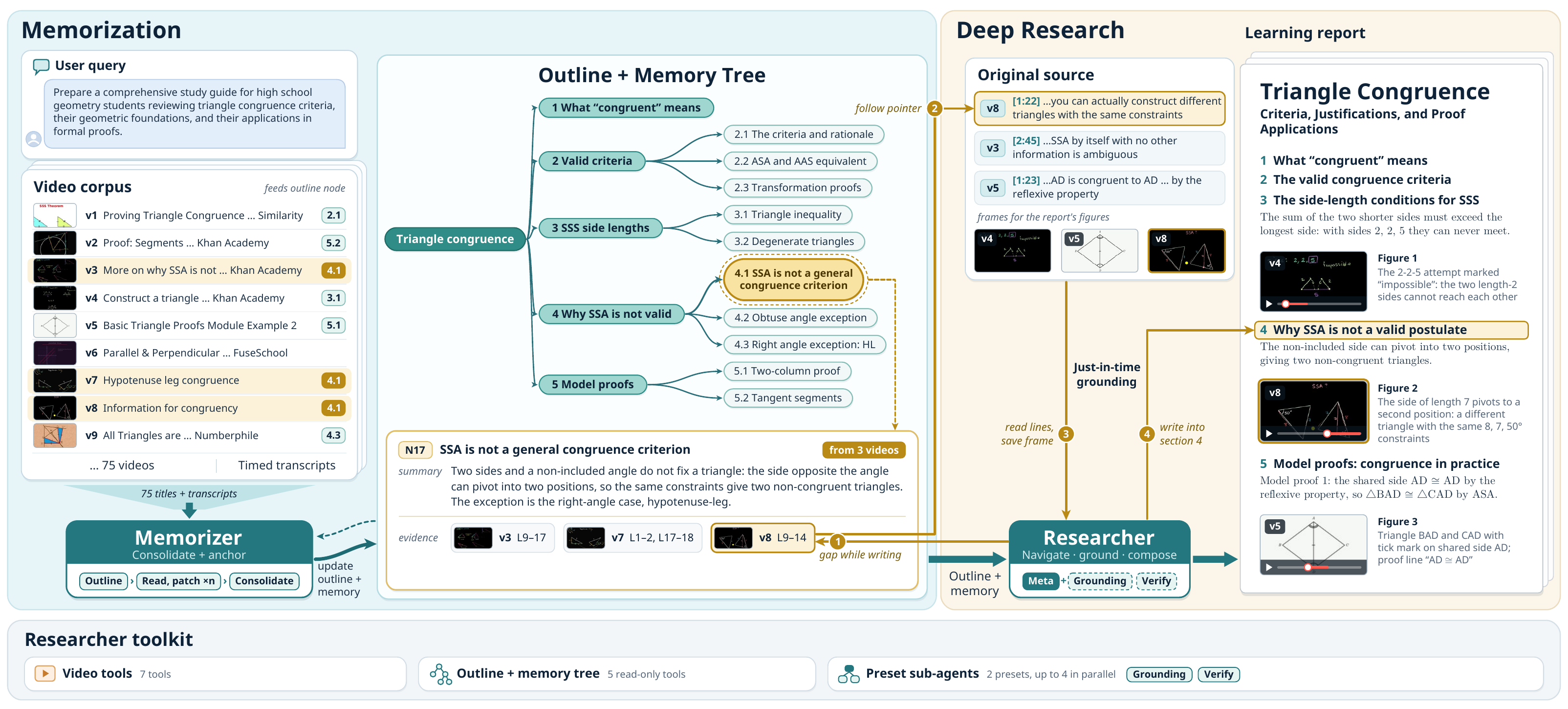}};
  \begin{scope}[x={(diagram.south east)},y={(diagram.north west)}]
    \node[anchor=west,inner sep=0,font=\fontsize{7}{7}\selectfont]
      at (0.087,0.908) {$q$};
    \node[anchor=west,inner sep=0,font=\fontsize{7}{7}\selectfont]
      at (0.101,0.736) {$\mathcal V$};
    \node[anchor=west,inner sep=0,font=\fontsize{7}{7}\selectfont]
      at (0.497,0.894) {$\mathcal M$};
    \node[anchor=west,inner sep=0,font=\fontsize{7}{7}\selectfont]
      at (0.705,0.894) {$\mathcal V$};
    \node[anchor=west,inner sep=0,font=\fontsize{7}{7}\selectfont]
      at (0.879,0.954) {$R$};
  \end{scope}
\end{tikzpicture}
  \vspace{-18pt}
  \caption{Overview of EVA. The Memorizer integrates knowledge across videos into a source-linked memory tree that also serves as a provisional report outline. A controller validates tree updates. Guided by this memory, the Researcher generates an illustrated learning report, selectively revisiting original transcripts, clips, and frames for fine-grained grounding.}
  \label{fig:framework}
\end{figure*}

\subsection{Deep research and report generation}
\label{sec:related-deep-research}
Deep research systems combine evidence gathering with document planning to synthesize multiple sources into cited reports. STORM and AutoSurvey investigate a topic or literature before outline-guided drafting \citep{shao2024storm,wang2024autosurvey}. Ptah coordinates research, writing and verification for reports with interleaved text and images \citep{zhang2026ptah}. Recursive summary trees and graph-community summaries organize large text collections at different levels of abstraction \citep{sarthi2024raptor,edge2024graphrag}. WebWeaver refines an outline during evidence acquisition, DualGraph separates knowledge and outline graphs, and General Agentic Memory links concise memory to recoverable session pages \citep{li2025webweaver,shi2026dualgraph,yan2025generalagenticmemorydeep}. During generation, FLARE retrieves with predicted upcoming sentences when they contain low-confidence tokens \citep{jiang2023active}. DeepResearch Bench and ResearchRubrics assess reports using task-specific reference reports or expert-written rubrics \citep{du2025deepresearchbench,sharma2025researchrubrics}. EVA studies this organization problem for video reporting, using one bounded summary/evidence hierarchy for memory and provisional outline navigation while retaining source access during writing.

\subsection{Knowledge synthesis from video collections}
\label{sec:related-video-synthesis}
Video understanding and retrieval provide evidence access for synthesis. VideoAgent uses iterative visual-tool calls for long-video questions, while VideoRAG integrates cross-video textual knowledge with visual clip retrieval \citep{wang2024videoagent,10.1145/3770854.3783944}. WikiVideo supplies expert-written event articles grounded in multiple videos, and MARQUIS separates retrieval, structured evidence extraction and cited article generation \citep{martin-etal-2026-wikivideo,chakraborty-etal-2026-marquis}. Educational interfaces organize instructional material as task summaries and source clips or structured interactive notes \citep{yang2025videomix,zhao2025noteit}. SciEducator generates multimodal guidance for scientific processes \citep{xu2026scieducator}. Our setting concerns instructional knowledge distributed across a collection, including complementary prerequisites, derivations and examples. Video2ReportBench provides source-localized, automatically constructed knowledge references for coverage and cross-video integration analysis.
\endgroup
\setlength{\parskip}{6pt}
\titleformat{\paragraph}[block]{\normalfont\bfseries}{}{0pt}{}
\titlespacing*{\paragraph}{0pt}{6pt}{0pt}
\begingroup
  \arxivholdfigure{figure*}{\arxivbenchmarkpipeline}
  \section{Method}
\label{sec:method}
\label{sec:method-overview}

Given a permitted video collection $\mathcal V$ and a request $q$, \eva{} produces a report $R$ with explanatory prose, localized citations and original frames. Figure~\ref{fig:framework} shows the two agent roles, instantiated with pretrained language models, role prompts, maintained state and controlled actions. EVA provides a structured memory-update interface for the \emph{Memorizer} and memory-navigation, source-inspection and report-authoring tools for the \emph{Researcher}.

\subsection{Memorizer: memory construction}
\label{sec:compact-memory}
\label{sec:memorizer}
Knowledge required for a coherent explanation is often scattered across multiple videos. To organize this knowledge, the Memorizer incrementally constructs a source-linked hierarchy that serves as both a knowledge memory and an evolving report outline.
\begin{equation}
  \operatorname{Memorizer}(\mathcal V)\to\mathcal M.
  \label{eq:memorizer}
\end{equation}
\noindent\textbf{Memory structure.}
The memory $\mathcal{M}$ is organized as a tree whose nodes contain compact summaries and evidence pointers to source transcript lines. Node headings and hierarchical relationships provide a provisional outline for the report, while summaries capture instructional knowledge and pointers preserve access to its original sources. A single node can integrate complementary explanations from multiple videos, organizing knowledge by topic rather than by individual source.

\begin{figure*}[t]
  \centering
  \includegraphics[width=\textwidth]{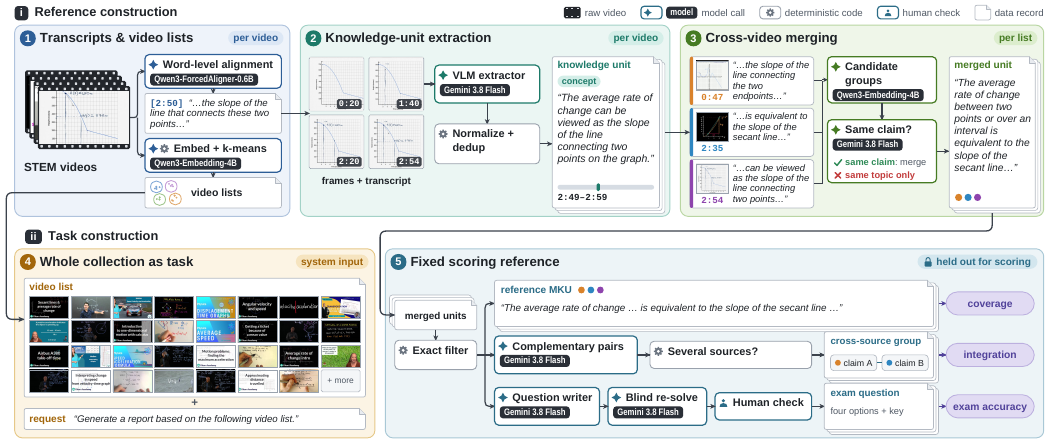}
  \caption{\textbf{Benchmark construction.} (i) Reference construction runs once over the full resource: word-aligned transcripts, collection clustering, knowledge-unit extraction from video windows and merging of units across the videos of each list into MKUs. (ii) Each of the 50 study collections becomes one task. The system receives the request and the whole video list. The collection's MKUs, cross-source groups and exam questions are held out for scoring. They define coverage, integration and exam accuracy, whereas image-text support, organization and non-redundancy do not use them.}
  \label{fig:benchmark-pipeline}
\end{figure*}

\paragraph{Joint construction.}
The Memorizer initializes the tree with a title-based outline and empty evidence lists. As it processes transcript batches, it updates summaries, evidence pointers, and the tree structure to integrate new knowledge. Structured patches add, revise, remove, reparent, or reorder nodes. A controller validates tree consistency, source-line references, and serialized size before applying each patch, returning correction feedback when validation fails. After all transcript batches have been processed, consolidation produces a compact memory snapshot.

The same patch updates remembered knowledge and its provisional outline together. In a linear-algebra run, a node initially records cofactor-based matrix inversion. Later readings extend its heading and summary with row reduction and geometric invertibility, add two children and retain earlier source pointers. The complete serialized memory is bounded to $\min(0.20T,18{,}000)$ builder tokens and 160 nodes, where $T$ counts transcript tokens.
Stable node identifiers allow topics to expand while retaining earlier source links. Rejected patches leave the last accepted tree intact for subsequent transcript batches.

\subsection{Researcher: report generation}
\label{sec:researcher}
While the compact memory captures the overall knowledge
structure, its summaries may omit derivations and visual
details needed for explanation. The Researcher uses this
memory to organize the report and selectively revisits
original sources to recover supporting evidence:
\begin{equation}
  \operatorname{Researcher}(q,\mathcal M,\mathcal V)\to R.
  \label{eq:researcher}
\end{equation}

\noindent\textbf{Memory-guided writing.}
The Researcher is implemented as a Meta author that
navigates the memory hierarchy to identify relevant
knowledge, plan report sections, and locate supporting
evidence. It has read-only access to memory, along with
source-inspection and report-authoring tools. Meta can
delegate targeted Grounding or Verification tasks to
workers that share the same memory and return their
findings, while Meta remains responsible for composing
and publishing the report.

The complete snapshot is supplied in Meta's and workers' initial contexts. Navigation tools provide subsequent access to individual nodes. Source records map cited transcript lines to timestamps, so a node can guide a localized transcript lookup or inspection of the corresponding video interval. During writing, the snapshot stays fixed while source observations enter the conversation. Node groupings guide planning without prescribing one report section per node.

\paragraph{Just-in-time source access.}
The Researcher follows memory pointers or searches the video collection to read transcripts, inspect frames, and watch clips. These observations support detailed explanations and localized citations, with selected original frames placed alongside the relevant text. Source inspection can precede or interleave with drafting, without modifying the shared memory.
\endgroup
\begingroup
  \arxivholdfigure{figure}{\arxivstatisticsfigure}
  \newcommand{\benchmarkstatisticslayout}[3]{%
    #3%
    \linespread{\arxivnormalspread}\selectfont
    \setlength{\parskip}{5pt}%
    \newpage
    #1#2\par
    \begin{arxivdisplay}{\linewidth}
      \captionsetup{type=figure}
      \arxivstatisticsfigure
    \end{arxivdisplay}%
  }
  \arxivplacewidefigure{\arxivbenchmarkpipeline}
  \section{Benchmark}
\label{sec:benchmark}

We introduce \bench{} to evaluate multimodal learning report
generation across 240 educational video collections with
independently constructed references and fixed exams, as shown
in Figure~\ref{fig:benchmark-pipeline}.

\subsection{Benchmark construction}
\label{sec:benchmark-construction}

\paragraph{Transcripts and video lists.}
We collect educational YouTube videos, assign primary subject
labels, and align transcripts to word-level timestamps with
Qwen3-ForcedAligner-0.6B~\citep{shi2026qwen3asr}. Using
Qwen3-Embedding-4B~\citep{zhang2025qwen3embedding}, we cluster
embeddings of titles, frame descriptions, and transcripts via
$k$-means and split or merge clusters into topic-focused video
lists retaining identifiers, metadata, and timed transcripts.

\paragraph{Knowledge-unit extraction and merging.}
For each video, Gemini-3.8-Flash~\citep{deepmind2026gemini38} acts
as a VLM extractor to produce self-contained claims and
reasoning steps with time spans from overlapping windows of
sampled frames and timed transcripts, followed by deterministic
normalization and deduplication. Per list, Qwen3-Embedding-4B
forms candidate groups and Gemini-3.8-Flash separates equivalent
claims from merely topical matches, merging equivalent claims
into \emph{merged knowledge units} (MKUs) preserving all source
videos and spans.

\paragraph{Task inputs and held-out references.}
Each collection defines one task whose system input provides
the full video list alongside the standardized request
\emph{``Generate a report based on the following video list.''},
holding all references out for scoring. Deterministic exact
filtering yields \emph{reference MKUs} for coverage.
Gemini-3.8-Flash identifies complementary MKU pairs with source
IDs hidden, and deterministic filtering retains disjoint-source
pairs as \emph{cross-source explanatory groups} for integration.

\paragraph{Fixed exam questions.}
We build ten four-option questions per study collection from
MKU-located transcript excerpts without access to reports or
reader answers. Gemini-3.8-Flash drafts each item and performs
a blind re-solve from cited passages alone. A human check then
retains verified items with a single defensible answer.
Integration items require evidence from two distinct videos,
with no filtering by model-reader accuracy.

\providecommand{\benchmarkstatisticslayout}[3]{#1#2\par#3}
\benchmarkstatisticslayout{%
\subsection{Data statistics}
\label{sec:benchmark-statistics}
}{%
The source corpus spans 19,111 videos from 119 channels,
totaling 1,764.8 hours. The 240 retained collections contain
19,068 videos, ranging from 40 to 162 per collection with a
median of 73, and 325,197 exact-filtered MKUs, as summarized
in Figure~\ref{fig:benchmark-statistics}.
For controlled experiments, we sample 50 study collections
containing 3,854 videos, stratified by subject and collection
size with a fixed seed across all subject areas. These collections provide
64,999 reference MKUs, 2,923 cross-source explanatory groups,
and 500 exam questions.
}{%
\begin{figure}[t]
  \centering
  \includegraphics[width=\linewidth]{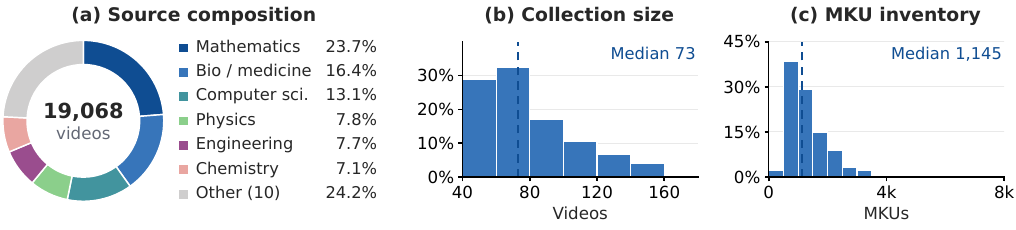}
  \caption{\textbf{Input statistics for all 240 collections.} (a) Primary labels of 19,068 videos: six largest labels and ten grouped labels. (b) Videos and (c) exact-filtered MKUs per collection. Bars show collection percentages. Dashed lines mark medians.}
  \label{fig:benchmark-statistics}
\end{figure}
}

\subsection{Evaluation}
\label{sec:knowledge-evaluation}

As shown in Figure~\ref{fig:benchmark-pipeline}, the held-out
references score \emph{coverage}, \emph{integration}, and
\emph{exam accuracy}, isolating how much source knowledge a
report recovers, connects across videos, and makes usable.
Coverage requires a fully taught MKU with anchored report evidence, a separate support check and no confirmed contradiction elsewhere in the report.

A fixed linear-algebra group illustrates the first two: one MKU
states that dependent columns collapse the plane to a line,
and another from a different video states that this collapse
prevents inversion. Teaching both separately counts only toward
coverage. Strict integration requires every member MKU and the
explicit link between shared outputs and non-invertibility. We
also evaluate image-text support, explanatory organization, and
non-redundancy, as detailed in Sections~\ref{sec:exp-setup} and~\ref{sec:exam-evaluation}.
\endgroup
\endgroup

\section{Experiments}
\label{sec:experiments}

We evaluate \eva{} through three research questions.
\textbf{RQ1:} How do different backbone models perform on multi-video report generation in terms of completion reliability and report quality?
\textbf{RQ2:} How do shared memory and just-in-time source access contribute to report quality?
\textbf{RQ3:} How useful are the generated reports, as measured by model-reader exams and human feedback?

\subsection{Settings}
\label{sec:automatic-evaluation}

\label{sec:exp-setup}

\paragraph{Metrics.}
Report quality comprises confirmed knowledge coverage, strict cross-video integration, image-text support, explanatory organization and non-redundancy. Integration requires coverage of every member MKU and an explicitly taught relation. Among the five metrics, only image-text support receives pixels. Avg. equally weights the five metrics on each model's assessable cohort, while success uses all 50 requests. Reports without figures lack assessable image-text pairs and drop out of the five-metric cohort, reducing $n$ for low-visual models. We use Gemini-3.8-Flash~\citep{deepmind2026gemini38} to evaluate report quality. Separate two-order preference comparisons assess complete reports. Model-reader exams measure accuracy on fixed questions under the specified evidence-use prompts. Report-quality protocols are in Appendix~\ref{sec:report-evaluation-details}.

\paragraph{Implementation Details.}
We compare backbones on the same 50 video collections, using a 128K-token context and a two-hour limit per writing attempt. Each backbone constructs its own source-only memory and performs all report-generation roles. Appendix~\ref{sec:implementation} provides the detailed configurations and execution policies.

\subsection{End-to-end comparison}
\label{sec:exp-main}

We evaluate 13 independent models. Table~\ref{tab:model-comparison} summarizes their completion rates and report quality.

\paragraph{Completion reliability.}
Structured memory construction and sustained writing create separate completion bottlenecks. Qwen3.5-9B and Ministral-3-8B publish only 8/50 and 3/50 reports. Most failures for these models occur before writing, after truncated patches, invalid trees or evidence references exhaust recovery. MiniCPM makes the second bottleneck explicit: 11/50 memories pass validation, but only 4/11 ensuing writing runs publish, with seven exhausting context. End-to-end success therefore depends on both maintaining the structured interface and completing the report episode.

\begingroup
  \RenewDocumentEnvironment{table*}{O{tbp}}{%
    \arxivdisplay{\linewidth}\captionsetup{type=table}%
  }{\endarxivdisplay}
  \let\small\footnotesize
  \begin{table*}[t]
\centering\small
\setlength{\tabcolsep}{1.75pt}
\caption{\textbf{End-to-end report generation across models.} Gemini-3.8-Flash evaluates published reports. Success uses all 50 requests. Visual statistics use published reports. The five quality metrics share an assessable cohort within each model, with size $n$ shown as $^{[n]}$ on Avg. Avg. excludes Success and visual statistics. Text ratings are scaled from 0--5 to 0--100. An em dash marks unavailable values.}
\label{tab:model-comparison}
\begin{tabular*}{\textwidth}{@{\extracolsep{\fill}}lrrrrrrrrr@{}}
\toprule
 & & \multicolumn{2}{c}{Knowledge (\%) $\uparrow$} & \multicolumn{3}{c}{Visual content} & \multicolumn{2}{c}{Text quality (0--100) $\uparrow$} & \\
\cmidrule(lr){3-4}\cmidrule(lr){5-7}\cmidrule(lr){8-9}
\tabhead[l]{Model for\\all roles} & \multicolumn{1}{c}{\tabhead{Success\\(\%) $\uparrow$}} & \multicolumn{1}{c}{\tabhead{Coverage}} & \multicolumn{1}{c}{\tabhead{Strict\\integration}} & \multicolumn{1}{c}{\tabhead{Visual\\reports (\%)}} & \multicolumn{1}{c}{\tabhead{Visuals/report\\Raw /\\supported}} & \multicolumn{1}{c}{\tabhead{Image-text\\support\\(\%) $\uparrow$}} & \multicolumn{1}{c}{\tabhead{Organization}} & \multicolumn{1}{c}{\tabhead{Non-red.}} & \multicolumn{1}{c@{}}{\tabhead{\textbf{Avg.}\\(0--100) $\uparrow$}} \\
\midrule
\rowcolor{black!8}[0pt][0pt]
\multicolumn{10}{@{}c@{}}{\textit{Proprietary Models}} \\
Gemini-3.6-Flash~\citep{deepmind2026gemini36} & 96.0 & 12.18 & 2.01 & 100.0 & 10.31 / 9.06 & 86.72 & 99.58 & 99.58 & 60.02$^{[48]}$ \\
Gemini-3.5-Flash-Lite~\citep{deepmind2026gemini35lite} & 58.0 & 5.16 & 1.00 & 79.3 & 2.83 / 2.52 & 94.38 & 91.30 & 100.00 & 58.37$^{[23]}$ \\
GPT-6 Luna~\citep{openai2026gpt6luna} & 78.0 & 7.99 & 0.82 & 25.6 & 1.38 / 1.36 & 98.00 & 98.00 & 100.00 & 60.96$^{[10]}$ \\
\midrule
\rowcolor{black!8}[0pt][0pt]
\multicolumn{10}{@{}c@{}}{\textit{Open-Source Models}} \\
Qwen3.5-9B~\citep{qwen2026qwen35} & 16.0 & 16.68 & 1.58 & 62.5 & 5.25 / 2.88 & 51.77 & 64.00 & 48.00 & 36.40$^{[5]}$ \\
Qwen3.5-27B~\citep{qwen2026qwen35} & 58.0 & 14.55 & 2.44 & 55.2 & 5.52 / 4.76 & 80.96 & 92.50 & 87.50 & 55.59$^{[16]}$ \\
Qwen3.6-35B-A3B~\citep{qwen2026qwen36} & 8.0 & 27.14 & 3.76 & 50.0 & 5.00 / 4.25 & 85.42 & 100.00 & 100.00 & 63.26$^{[2]}$ \\
Qwen3.8-27B~\citep{qwen2026qwen38} & 96.0 & 25.37 & 3.94 & 100.0 & 35.44 / 31.21 & 89.12 & 99.17 & 95.00 & 62.52$^{[48]}$ \\
Gemma-4-31B-it~\citep{gemma2026gemma4} & 86.0 & 6.39 & 0.94 & 74.4 & 9.05 / 6.09 & 68.29 & 98.75 & 100.00 & 54.87$^{[32]}$ \\
Ministral-3-8B~\citep{liu2026ministral3} & 6.0 & 1.26 & 0.00 & 66.7 & 5.33 / 2.00 & 61.54 & 60.00 & 70.00 & 38.56$^{[2]}$ \\
Mistral-Small-4-119B~\citep{mistral2026small4} & 36.0 & 6.72 & 0.28 & 61.1 & 5.50 / 1.44 & 42.03 & 81.82 & 63.64 & 38.90$^{[11]}$ \\
MiniCPM-V4.7-35B-A3B~\citep{openbmb2026minicpm47} & 8.0 & 14.73 & 1.58 & 75.0 & 5.25 / 3.50 & 67.78 & 86.67 & 93.33 & 52.82$^{[3]}$ \\
DeepSeek-V4.1-Flash~\citep{deepseek2026v41flash} & 62.0 & 33.78 & 7.84 & 100.0 & 20.65 / 18.87 & 92.68 & 100.00 & 98.67 & 66.59$^{[30]}$ \\
GLM-5.3-Flash~\citep{zai2026glm53flash} & 98.0 & 26.79 & 5.05 & 95.9 & 11.90 / 10.39 & 87.64 & 98.72 & 99.57 & 63.56$^{[47]}$ \\
\bottomrule
\end{tabular*}
\end{table*}
\endgroup

\begin{samepage}
\paragraph{Report quality.}
Completion, readable exposition and knowledge recovery remain distinct outcomes. Qwen3.8-27B publishes 48/50 reports and scores 99.17 in organization and 95.00 in non-redundancy, yet covers 25.37\% of reference knowledge and integrates 3.94\% of cross-source groups. Gemma-4-31B similarly publishes 43/50 reports but covers only 6.39\%.
Strict integration demands every constituent MKU and an explicit cross-source link, so omitting any single unit leaves a group incomplete.
Backbones also vary sharply in visual density: Qwen3.8-27B and DeepSeek-V4.1-Flash embed 35.44 and 20.65 visuals per report, with 89.12\% and 92.68\% supported. DeepSeek-V4.1-Flash attains the highest coverage among the open-source models in Table~\ref{tab:model-comparison}, at 33.78\%. GPT-6 Luna embeds 1.38 visuals per report.
\par
\end{samepage}

\paragraph{External baselines.}
In Table~\ref{tab:report-baseline-comparison}, using the same backbone Qwen3.8-27B, EVA is consistently preferred over adapted STORM, AutoSurvey and WebWeaver on all five criteria across 48, 44 and 13 jointly published tasks (100.0\%, 90.9\% and 73.1\% Overall), while publishing far more reliably than WebWeaver (96.0\% vs.\ 26.0\% success). Against AutoSurvey, EVA uses 83.5\% fewer words and receives 100.0\% non-redundancy preference.

\begingroup
  \let\arxivtable\table
  \let\endarxivtable\endtable
  \RenewDocumentEnvironment{table}{O{tbp}}{\arxivtable[!htbp]}{\endarxivtable}
  \begin{table}[t]
\centering\small
\caption{\textbf{Preference over adapted baselines.} Qwen3.8-27B is used throughout. Gemini-3.8-Flash sees complete reports, including EVA's figures. Success uses 50 tasks, with EVA at 96.0\%. Superscripts give jointly published pairs. Ties, including order disagreements, receive half credit.}
\label{tab:report-baseline-comparison}
\setlength{\tabcolsep}{0.7pt}
\begin{tabular*}{\columnwidth}{@{\extracolsep{\fill}}lrrrrrr@{}}
\toprule
 & & \multicolumn{5}{c}{EVA preference (\%) $\uparrow$} \\
\cmidrule(lr){3-7}
\tabhead[l]{Baseline} & \multicolumn{1}{c}{\tabhead{Success\\(\%)}} & \multicolumn{1}{c}{\tabhead{Synth.}} & \multicolumn{1}{c}{\tabhead{Prereq.}} & \multicolumn{1}{c}{\tabhead{Conn.}} & \multicolumn{1}{c}{\tabhead{Non-red.}} & \multicolumn{1}{c@{}}{\tabhead{\textbf{Overall}}} \\
\midrule
STORM & 100.0 & 100.0 & 100.0 & 100.0 & 100.0 & \textbf{100.0}$^{[48]}$ \\
AutoSurvey & 92.0 & 85.2 & 87.5 & 85.2 & 100.0 & \textbf{90.9}$^{[44]}$ \\
WebWeaver & 26.0 & 73.1 & 69.2 & 61.5 & 80.8 & \textbf{73.1}$^{[13]}$ \\
\bottomrule
\end{tabular*}
\end{table}
\endgroup

\subsection{Memory and just-in-time source access}
\label{sec:exp-ablations}

\subsubsection{Memory}
\label{sec:further-memory-analysis}
\paragraph{Knowledge coverage and source complementarity.}
\label{sec:memory-analysis}
GLM-5.3-Flash retains source access with and without its own source-only memory. Across 49 jointly published collections in Figure~\ref{fig:glm-memory-study}, memory raises coverage from 20.49\% to 26.67\%, a 6.18 pp gain, and strict integration from 3.49\% to 5.26\%, a 1.77 pp gain. Coverage rises in 32/49 cases.

\begin{samepage}
Memory gains are larger when complementary knowledge is dispersed across videos. With input-only cutpoints fixed on all 50 collections, the low, medium and high complementarity groups show coverage gains of 0.73, 7.63 and 10.36 pp in Figure~\ref{fig:glm-memory-study}(c). In a linear regression adjusting for video count, reference size and transcript length across the 49 pairs, a one-standard-deviation increase in complementarity is associated with a 4.27~pp larger coverage gain.
\par
\end{samepage}

\begin{arxivdisplay}{\linewidth}
  \captionsetup{type=figure}
  \includegraphics[width=\linewidth]{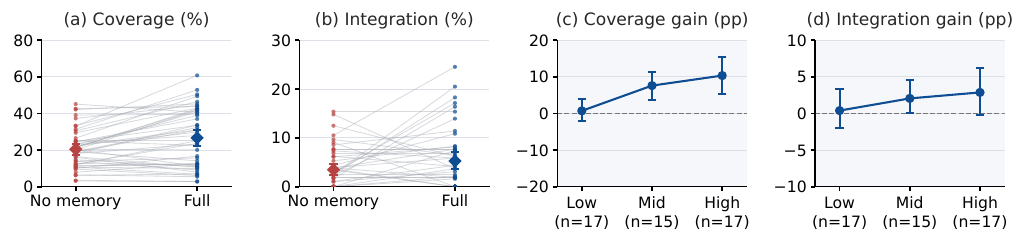}
  \caption{\textbf{Memory outcomes and complementarity.}
    Panels (a) and (b) show coverage and strict integration for GLM-5.3-Flash on 49 paired collections.
    Lines connect No memory (red) and Full (blue) for each collection. Diamonds show means.
    Panels (c) and (d) show the corresponding gains in percentage points by source complementarity, computed as Full minus No memory.
    Bars show 95\% collection-bootstrap intervals.}
  \label{fig:glm-memory-study}
  \label{fig:memory-knowledge-pairs}
  \label{fig:memory-dispersion-gain}
\end{arxivdisplay}

\begin{arxivpair}{.423}{%
  \setkeys{Gin}{trim=0 10.8bp 0 5.5bp,clip}%
  \arxivmemorytransfer}
  \arxivholdfigure{figure}{\arxivmemorytransfer}%
  \paragraph{Memory reuse across models.}
\label{sec:memory-transfer}
A frozen hierarchy also carries usable knowledge across writer checkpoints. Both Qwen writers reuse the same GLM-5.3-Flash banks. With source access and role policies retained in their no-memory controls, coverage increases from 14.89\% to 31.21\% for Qwen3.5-9B and from 29.04\% to 43.54\% for Qwen3.8-27B on 26 and 13 paired collections, as shown in Figure~\ref{fig:memory-transfer}. Both gains remain positive under annotated-unknown sensitivity analysis.

\begin{figure}[tbp]
  \centering
  \includegraphics[width=\linewidth]{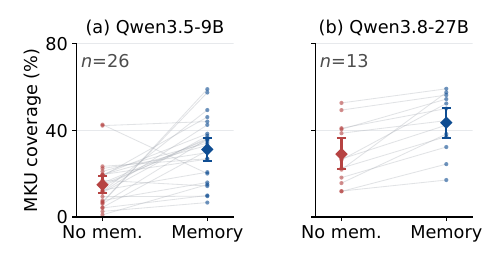}
  \caption{\textbf{Frozen-memory reuse across models.} Lines join the two report conditions for each collection, with $N=26/13$. Diamonds and bars show collection-equal means and 95\% collection-bootstrap intervals. Red/blue denote No memory/Memory.}
  \label{fig:memory-transfer}
\end{figure}%
\end{arxivpair}

\newpage
\subsubsection{Just-in-time source access}
\begingroup
\setlength{\parskip}{10pt}

We examine whether just-in-time source access adds value beyond a pre-built memory hierarchy by ablating generation-time grounding tools and visual presentation in Table~\ref{tab:memory-jit-summary}. Holding the constructed memory and writer fixed, disabling source inspection leaves Full preferred in 64.6\% of 48 valid pairs, showing that compact summaries alone cannot replace on-demand verification of detailed steps and evidence in original transcripts and video frames.

\begin{arxivdisplay}{\linewidth}
  \captionsetup{type=table,singlelinecheck=false}
  \RenewDocumentEnvironment{table}{O{tbp}}{}{}
  \renewcommand{\arraystretch}{1.4}
  
\begin{table}[t]
\centering\small
\caption{Ablation of just-in-time access, source pointers, and image presentation.}
\label{tab:memory-jit-summary}
\setlength{\tabcolsep}{5pt}
\begin{tabular*}{\columnwidth}{@{\extracolsep{\fill}}lrr@{}}
\toprule
\tabhead[l]{Ablated variant (vs.\ Full EVA)} & \multicolumn{1}{c}{\tabhead{Full pref.\\(\%) $\uparrow$}} & \multicolumn{1}{c@{}}{\tabhead{$N$}} \\
\midrule
w/o Just-in-time access & 64.6 & 48 \\
w/o Source pointers & 57.1 & 49 \\
w/o Image presentation & 93.9 & 49 \\
\bottomrule
\end{tabular*}
\end{table}
\end{arxivdisplay}

Removing explicit source pointers while keeping source search available narrows Full's advantage to 57.1\% across 49 pairs, indicating that direct video-line locators still guide targeted retrieval. Finally, withholding rendered images from the same 49 Full reports while preserving prose and captions yields 93.9\% preference for the image-bearing version, demonstrating the explanatory value of grounded figures alongside text, as illustrated in Figure~\ref{fig:visual-grounding-case}.

\begin{arxivdisplay}{\linewidth}
  \captionsetup{type=figure}
  \includegraphics[width=.493\linewidth]{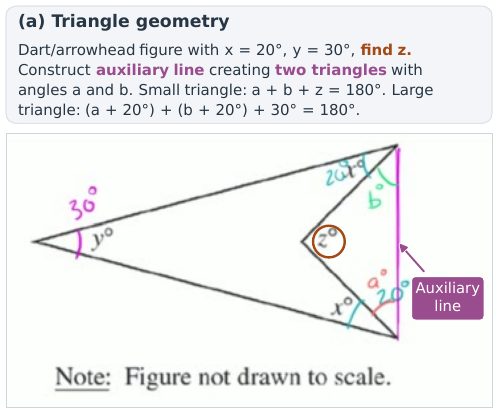}\hfill
  \includegraphics[width=.493\linewidth]{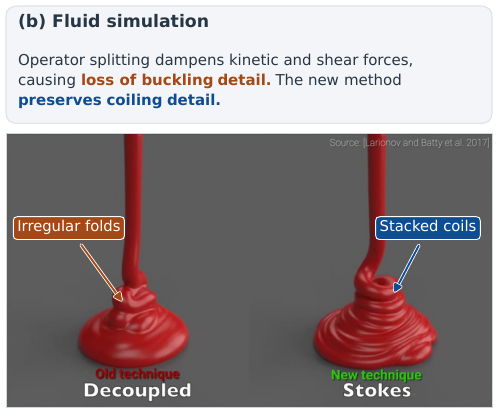}
  \caption{\textbf{How video frames support report explanations.}
    (a) The auxiliary line forms the two triangles used to derive the angle equations (list166, 175.4\,s).
    (b) The honey simulation contrasts irregular folds on the left with stacked coils on the right (list189, 74.7\,s).
    We added highlights and callouts to link each report excerpt to its source frame.}
  \label{fig:visual-grounding-case}
\end{arxivdisplay}

\endgroup
\subsection{Exam-based evaluation}
\label{sec:exam-evaluation}
\begingroup
  \arxivholdfigure{figure}{\arxivexamfigure}
  \AddToHookNext{cmd/paragraph/before}{%
    \newpage
    \begin{arxivdisplay}{\linewidth}
      \captionsetup{type=figure}
      \arxivexamfigure
    \end{arxivdisplay}%
  }
  \begin{figure}[t]
  \centering
  \begin{minipage}[t]{.485\linewidth}
          \centering\sffamily\small\textbf{(a) Full report vs. no report}\par\smallskip
          \includegraphics[width=\linewidth]{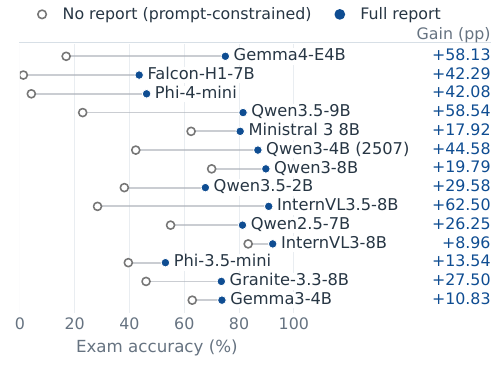}
        \end{minipage}\hfill
        \begin{minipage}[t]{.485\linewidth}
          \centering\sffamily\small\textbf{(b) Report generation conditions}\par\smallskip
          \includegraphics[width=\linewidth]{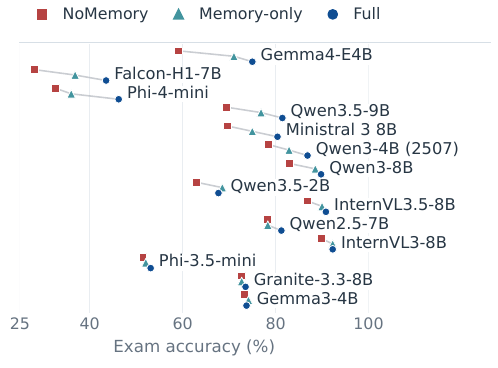}
        \end{minipage}%
  \caption{\textbf{Exam accuracy with learning reports.} All 14 selected readers answer the same 480 questions from 48 collections in separate contexts. (a) Full reports versus the prompt-constrained no-report baseline. The gain column gives differences in percentage points. (b) Reports generated under NoMemory, Memory-only and Full. The axis starts at 25\%. Markers show point estimates, with vertical offsets in (b) to reveal ties.}
  \label{fig:exam-reading-benefit}
  \label{fig:exam-report-conditions}
\end{figure}

We evaluate 14 selected model readers on 480 fixed questions from 48 collections with reports under all three generation conditions. Qwen3.6-35B-A3B authors the reports, using GLM-built banks when memory is enabled. Readers receive report text and captions, without pixels, in fresh contexts. The no-report prompt permits only question-and-option evidence. Readers were selected using Full-report gains before Memory-only evaluation.

\paragraph{Benefit of reading a report.}
Under this constrained evidence-use protocol, Full reports raise accuracy by 8.96 to 62.50 pp across the 14 selected readers in Figure~\ref{fig:exam-reading-benefit}(a). Qwen3.5-9B rises from 22.92\% to 81.46\%. The result shows that these readers can use information supplied by the report.

\paragraph{Effect of report generation.}
Holding the questions and reader fixed, Full reports outperform NoMemory reports for all 14 readers, with a mean gain of 7.14 pp and a range of 0.42 to 15.83 pp, as shown in Figure~\ref{fig:exam-report-conditions}(b). Both report conditions retain source access, so this gain reflects the additional usable information produced by memory-enabled generation. Relative to Memory-only, adding source access improves 11 readers, ties one and decreases two, averaging +2.89 pp.
\endgroup

\subsection{Human evaluation}
\label{sec:human-evaluation}
\begingroup
\widowpenalty=10000
We evaluate report excerpts through human judgments of perceived usefulness and evidence support. Positive ratings reached 90.9\% for helping topic understanding and 72.7\% for willingness to reuse the report. In the evidence assessment, 93.5\% of image-text pairs were judged to support their associated visual claims, while 64.3\% of evaluated passages were judged to adequately explain the corresponding reference knowledge points.

\par
\endgroup
\section{Conclusion}
\label{sec:conclusion}
In this paper, we present EVA, a multimodal deep research framework for turning educational video collections into coherent, illustrated learning reports. By jointly synthesizing dispersed concepts into a source-linked memory hierarchy and selectively revisiting original transcripts and video frames during writing, EVA addresses both cross-collection knowledge organization and fine-grained visual grounding. To support knowledge-level evaluation, we further introduce Video2ReportBench with 240 collections, independently constructed knowledge references, cross-source explanatory groups, and fixed exam questions. Experiments across 13 backbones and adapted research baselines demonstrate strong overall preference of 90.9\% and 73.1\% over AutoSurvey and WebWeaver with compact, non-redundant exposition, while controlled ablations, model-reader exams, and human assessments verify the complementary benefits of shared memory and just-in-time visual grounding. We hope EVA and Video2ReportBench provide a grounded foundation for developing and evaluating multimodal research agents over long-horizon video collections.

\begingroup
\clearpage
\small
\setlength{\bibsep}{3pt plus 1pt minus 1pt}

\endgroup

\clearpage
\appendix
\renewcommand{\thetable}{S\arabic{table}}
\renewcommand{\thefigure}{S\arabic{figure}}
\renewcommand{\theequation}{S\arabic{equation}}
\setcounter{table}{0}
\setcounter{figure}{0}
\setcounter{equation}{0}
\begingroup
\RenewDocumentEnvironment{table*}{O{tbp}}{%
  \arxivdisplay{\linewidth}\captionsetup{type=table}%
}{\endarxivdisplay}
\section{EVA Agent}
\label{sec:reproducibility}

\subsection{Implementation Settings}
\label{sec:implementation}
\paragraph{Memory construction.}
Local builders use a 131,072-token context, a 12,288-token output limit, temperature 0.2, top-$p$ 0.8 and seed 17. They tokenize the same transcripts with their own tokenizers, targeting 7,000-token chunks and limiting batches to eight chunks or 18,000 tokens. GLM-5.3-Flash uses its default top-$k$ and low reasoning. The other local builders use top-$k=20$. Each update allows one correction. Recovery uses up to three summary-compression rounds targeting 70\% of the memory budget. Summary retrieval ranks lexical overlap.

\paragraph{Writing budgets.}
Local writers use the same context and seed with temperature 0.6, top-$p$ 0.95 and top-$k=20$. Full and the end-to-end comparison use 7,200-second attempts. Meta has 120 turns before finalization and up to six context restarts. Up to four workers can run concurrently. Each has 25 turns by default, capped at 60, with three restarts and 900 seconds. Meta and compaction can output 16,384 tokens each, and workers can output 8,192.

\subsection{End-to-End and Baseline Comparisons}
\label{sec:baseline-register}

\subsubsection{Independent memory-and-report comparison}
\label{sec:end-to-end-protocol}
Ministral~\citep{liu2026ministral3} and MiniCPM~\citep{openbmb2026minicpm47} receive all frames from each requested clip with timestamps. The other local backbones receive native video input.

\subsubsection{Adapted text research baselines}
\label{sec:qwen-external-baselines}
We adapt STORM~\citep{shao2024storm}, AutoSurvey~\citep{wang2024autosurvey} and WebWeaver~\citep{li2025webweaver} to answer the same 50 video-list requests as EVA. Baseline retrieval is limited to the original transcripts of the requested collection. STORM gathers evidence from several perspectives before drafting sections. AutoSurvey drafts from an outline and revisits its citations. WebWeaver updates its outline as it searches for evidence.
All four systems use Qwen3.8-27B and share the writing context and sampling settings in Appendix~\ref{sec:implementation}.

\begin{table*}[t]
\centering\small
\caption{\textbf{Multimodal preference.} W/L/T are EVA wins, losses and ties over jointly published reports with valid judgments in both orders. Order disagreements count as ties. The multimodal judge sees EVA figures. Intervals use 10,000 collection bootstrap draws.}
\label{tab:baseline-preference-details}
\setlength{\tabcolsep}{5pt}
\begin{tabular*}{\textwidth}{@{\extracolsep{\fill}}lrrrrr@{}}
\toprule
\tabhead[l]{Baseline} & \multicolumn{1}{c}{\tabhead{$N$}} & \multicolumn{1}{c}{\tabhead{W/L/T}} & \multicolumn{1}{c}{\tabhead{Order\\disagreements}} & \multicolumn{1}{c}{\tabhead{Multimodal\\EVA pref. (\%)}} & \multicolumn{1}{c@{}}{\tabhead{Bootstrap\\interval}} \\
\midrule
STORM & 48 & 48/0/0 & 0 & 100.0 & [100.0, 100.0] \\
AutoSurvey & 44 & 38/2/4 & 4 & 90.9 & [83.0, 97.7] \\
WebWeaver & 13 & 8/2/3 & 3 & 73.1 & [50.0, 92.3] \\
\bottomrule
\end{tabular*}
\end{table*}
\endgroup
\section{Benchmark and Evaluation}
\label{sec:benchmark-evaluation}

\subsection{Report Quality Evaluation}
\label{sec:report-evaluation-details}
\begin{samepage}
Coverage uses the full reference inventory $\mathcal U_i$ of collection $i$. Unresolved MKUs stay in the denominator.
\begin{equation}
 C(R_i)=\frac{1}{|\mathcal U_i|}
   \sum_{u\in\mathcal U_i}
   \mathrm{1}[\operatorname{label}(R_i,u)=\mathrm{covered}].
 \label{eq:confirmed-coverage}
\end{equation}
\par
\end{samepage}
All fixed cross-source groups enter the integration denominator. The judge also checks paragraph support and whole-report counterclaims for the relation. Organization and non-redundancy use paragraph-anchored integer scores from 0 to 5, rescaled to 0--100.

\paragraph{Report preference.}
The text judge sees only the request, video-list metadata and anonymous reports with captions. A pair requires valid judgments in both orders. Order disagreements count as ties. With $W$ wins, $L$ losses and $T$ ties, preference is $100(W+T/2)/(W+L+T)$.

\paragraph{Uncertainty.}
Paired estimates weight collections equally when both reports are published. We use 95\% collection-bootstrap intervals. Sensitivity ranges assign unresolved judgments to their extremes using the same denominators.

\subsection{Human Evaluation}
\label{sec:human-evaluation-details}
One evaluator reviews excerpts and evidence pairs from 40 reports spanning 14 backbone configurations, with model and condition identities hidden. The reading task covers 11 excerpts. Evidence checks cover 46 image-text pairs and 14 scored passage-reference pairs, with one passage pair skipped. We select verbatim report passages by lexical alignment to reference knowledge, independently of automatic scores. Twenty-five reference items lack a reliable matching passage and are left unassigned.

Human and Gemini judgments agree on 35 of 46 image-text pairs (76.1\%, Cohen's $\kappa=-0.10$). On the other pairs, the human is more favorable on eight and Gemini on three.
\end{document}